\documentclass[conference]{IEEEtran}
\usepackage{cite}
\usepackage{graphicx}
\usepackage{booktabs}
\usepackage{multirow}
\usepackage{tabularx}
\usepackage{float}
\usepackage{microtype}
\usepackage{xurl}
\usepackage{amsmath}
\usepackage{amssymb}
\usepackage{amsfonts}
\usepackage{textcomp}
\usepackage{xcolor}
\usepackage{tikz}
\usetikzlibrary{arrows.meta,positioning,fit}

\makeatletter
\providecommand{\@LN}[2]{}
\providecommand{\@LN@col}[1]{}
\makeatother

\newcommand{\method}{\textsc{EviMem}}

\title{Experience Is Not Evidence: Toward Evidence-Governed Memory for
Clinical Diagnostic Agents}

\author{\IEEEauthorblockN{\normalfont\fontsize{9}{10}\selectfont
\begin{tabular}{@{}c@{}}
\makebox[.306\textwidth][c]{\begin{tabular}[t]{@{}c@{}}
{\fontsize{11}{12}\selectfont Zijian Xu}\\[2pt]
Department of Health Outcomes\\
\& Biomedical Informatics\\
University of Florida\\
Gainesville, FL, USA\\
xu.zijian@ufl.edu
\end{tabular}}%
\hspace{0.017\textwidth}%
\makebox[.306\textwidth][c]{\begin{tabular}[t]{@{}c@{}}
{\fontsize{11}{12}\selectfont Hongyu Chen}\\[2pt]
Department of Health Outcomes\\
\& Biomedical Informatics\\
University of Florida\\
Gainesville, FL, USA\\
hongyuchen1@ufl.edu
\end{tabular}}%
\hspace{0.017\textwidth}%
\makebox[.306\textwidth][c]{\begin{tabular}[t]{@{}c@{}}
{\fontsize{11}{12}\selectfont Tahmid Hussain}\\[2pt]
Department of Pharmaceutical\\
Outcomes \& Policy\\
University of Florida\\
Gainesville, FL, USA\\
hussain.tahmid@ufl.edu
\end{tabular}}\\\noalign{\vskip 9pt}
\makebox[.306\textwidth][c]{\begin{tabular}[t]{@{}c@{}}
{\fontsize{11}{12}\selectfont Qi Xu}\\[2pt]
Department of Health Outcomes\\
\& Biomedical Informatics\\
University of Florida\\
Gainesville, FL, USA\\
qixu@ufl.edu
\end{tabular}}%
\hspace{0.017\textwidth}%
\makebox[.306\textwidth][c]{\begin{tabular}[t]{@{}c@{}}
{\fontsize{11}{12}\selectfont Md Mahmudul Hasan}\\[2pt]
Department of Pharmaceutical\\
Outcomes \& Policy\\
University of Florida\\
Gainesville, FL, USA\\
hasan.mdmahmudul@ufl.edu
\end{tabular}}%
\hspace{0.017\textwidth}%
\makebox[.306\textwidth][c]{\begin{tabular}[t]{@{}c@{}}
{\fontsize{11}{12}\selectfont Mei Liu}\\[2pt]
Department of Health Outcomes\\
\& Biomedical Informatics\\
University of Florida\\
Gainesville, FL, USA\\
mei.liu@ufl.edu
\end{tabular}}%
\end{tabular}}}

\begin{document}
\maketitle
\raggedbottom

\begin{abstract}
Self-evolving LLM-based medical agents promise to improve as patient
encounters accumulate. Memory is central to this process, allowing lessons from completed
encounters to persist beyond the cases that produced them. Yet experience is
not evidence, and a case-derived lesson does not earn authority to guide
subsequent patients merely because it can be stored or retrieved. We therefore
propose \method{} (\textbf{Empirically Informed Experience Memory}), a
framework for moving self-evolving clinical diagnostic agents toward
evidence-governed memory by separating case-level experience formation from
cross-patient reuse qualification. After completing each diagnosis, the agent
reflects on the patient's clinical trajectory and organizes the resulting case-derived
experience into candidate memories. Each candidate is evaluated by comparing
diagnostic outcomes with and without the memory across patient-disjoint
eligible cases. Candidates with sufficient empirical support enter the
\textsc{Active} memory bank. At inference, only applicable \textsc{Active}
memories may guide diagnostic inquiry, while the final diagnosis remains
grounded in current-patient observations. On MedDialogRubrics, \method{}
achieves a diagnostic Accuracy of $61.87\%$, outperforming Raw Experience by
5.80 percentage points. In an independent accumulation analysis, Accuracy
increases from $52.3\%$ with 250 Source cases to $57.2\%$ with 1,000 Source
cases, indicating an overall improvement as qualified experience accumulates.
These findings support cross-patient outcome qualification as a practical step
toward evidence-governed experience reuse.
\end{abstract}


\section{Introduction}

LLM-based medical agents have demonstrated strong capabilities in clinical decision-making,
including history taking, information gathering, differential diagnosis, and
care planning \cite{hager2024clinical,baniharouni2026lacdm,rose-etal-2025-meddxagent}.
However, clinical expertise depends not only on knowledge and reasoning at a
given time, but also on learning from accumulated experience. Within clinical
diagnosis, this need has motivated self-evolving clinical diagnostic agents
that learn from completed cases
\cite{ren2026dxevolve,wu2026uehr,he2026evoclinician}. Rather than
repeatedly updating model parameters, these agents preserve prior trajectories,
feedback, and outcomes as reusable experience to guide subsequent decisions.

Existing work lets agents accumulate experience by distilling successful and
failed trajectories into reusable reflections, reasoning
patterns, or clinical lessons
\cite{shinn2023reflexion,zhao2024expel,ouyang2026reasoningbank,ren2026dxevolve}.
Other work studies how this experience should be organized and adapted over
time, for example by
consolidating related memories, specifying their conditions of use, updating
their utility, and retrieving them according to the current case
\cite{ouyang2026reasoningbank,wu2026uehr,xiao2026experienceweaver}. Together,
these methods allow agents to reuse lessons across cases rather
than approaching every new task from scratch. However, an experience that has
been accumulated, organized, and judged relevant may still be unhelpful or
harmful when applied to a new patient. For example, asking about recent travel
early in a febrile illness may accelerate one diagnosis but waste a limited
question in another. The central challenge is therefore not merely how agents
accumulate and retrieve experience, but how case-derived experience earns
sufficient empirical support and reuse authority to influence future clinical
decisions.

Medical research addresses a related problem by distinguishing a single-case
observation from evidence of broader applicability. An observation from one
patient may motivate a hypothesis, but does not establish that the same
conclusion holds across patients. Establishing broader applicability requires
evaluation in additional eligible patients against an explicit comparator,
with attention to both benefit and harm
\cite{hernan2016target,guyatt2008grade}. We
translate this distinction into two stages of agent memory: an experience
formation mechanism that turns completed cases into candidate lessons, and a
reuse qualification mechanism that evaluates these lessons across eligible
patients before they can guide future decisions. In this view, experience is
generated from individual cases, but the authority to reuse it is earned from
cross-patient outcomes.

We propose \method{} (\textbf{Empirically Informed Experience Memory}), a
framework for moving self-evolving clinical diagnostic agents toward
evidence-governed experience memory. Our contributions are threefold:

\begin{itemize}
    \item We introduce a case-level experience formation process that reflects
    on completed clinical trajectories and organizes the resulting
    case-derived experiences into candidate memories. Each candidate retains
    its source provenance and specifies its applicability and exclusion
    conditions.

    \item We develop a cohort-level reuse qualification protocol that evaluates
    candidate memories through paired, comparator-controlled consultations on
    patient-disjoint eligible cases. Observed helpful and harmful transfers
    inform whether each memory is \textsc{Active}, \textsc{Insufficient}, or
    \textsc{Withheld}. At inference, only applicable \textsc{Active} memories
    may guide diagnostic inquiry, while the final diagnosis remains grounded
    in current-patient observations.

    \item We evolve case-derived experience into a qualified memory bank on
    MedDialogRubrics and evaluate \method{} under a frozen, patient-disjoint
    protocol. The evaluation examines diagnostic performance, experience
    accumulation, and the empirical effectiveness of reusing accumulated
    experience across patients.
\end{itemize}

\section{Related Work}

\paragraph{Clinical diagnostic agents.}
LLM-based medical agents have demonstrated growing capabilities in clinical
diagnosis by gathering multimodal clinical information and integrating
longitudinal patient records
\cite{hager2024clinical,baniharouni2026lacdm,jou2025exprag,xu2024ramehr}.
Advances in clinical representation learning and retrieval further support
these decisions
\cite{xu2026akitransformer,li2026dtbehrt,li2025autoencoder,li2025smart,liang2026orca,
liang2026probes}. However, most systems operate within individual encounters
and do not systematically learn from outcomes across cases, limiting their
ability to correct recurring errors and adapt to new clinical contexts.

\paragraph{Agent memory.}
Agent memory enables LLM agents to preserve information from completed
interactions and reuse it in subsequent decisions. General-purpose approaches
convert feedback, trajectories, and reasoning processes into reusable memory
\cite{shinn2023reflexion,zhao2024expel,ouyang2026reasoningbank}, and clinical
agents extend this paradigm to completed patient encounters
\cite{ren2026dxevolve,wu2026uehr,he2026evoclinician}. Recent studies also
examine grounded memory construction and how memory management shapes
experience-following behavior
\cite{yang2025cfgm,xiong2026memorymanagement}. Together, these methods advance
how memory is formed and used, but accumulating and retrieving case-derived
memories by relevance does not establish that a memory benefits other patients.

\paragraph{Memory evolution.}
Recent work treats agent memory not as a static repository, but as an evolving
knowledge structure that is continually refined as new experiences and
feedback become available \cite{gsem2026,skemex2026,moll2026grasp}. Memories
can be updated, integrated, reorganized, or retired over time
\cite{xu2025amem,zhong2024memorybank}. However, these operations do not
directly test whether a case-derived clinical memory benefits additional
eligible patients relative to an explicit comparator.

\section{Method}

\begin{figure*}[!t]
\centering
\includegraphics[width=.98\textwidth]{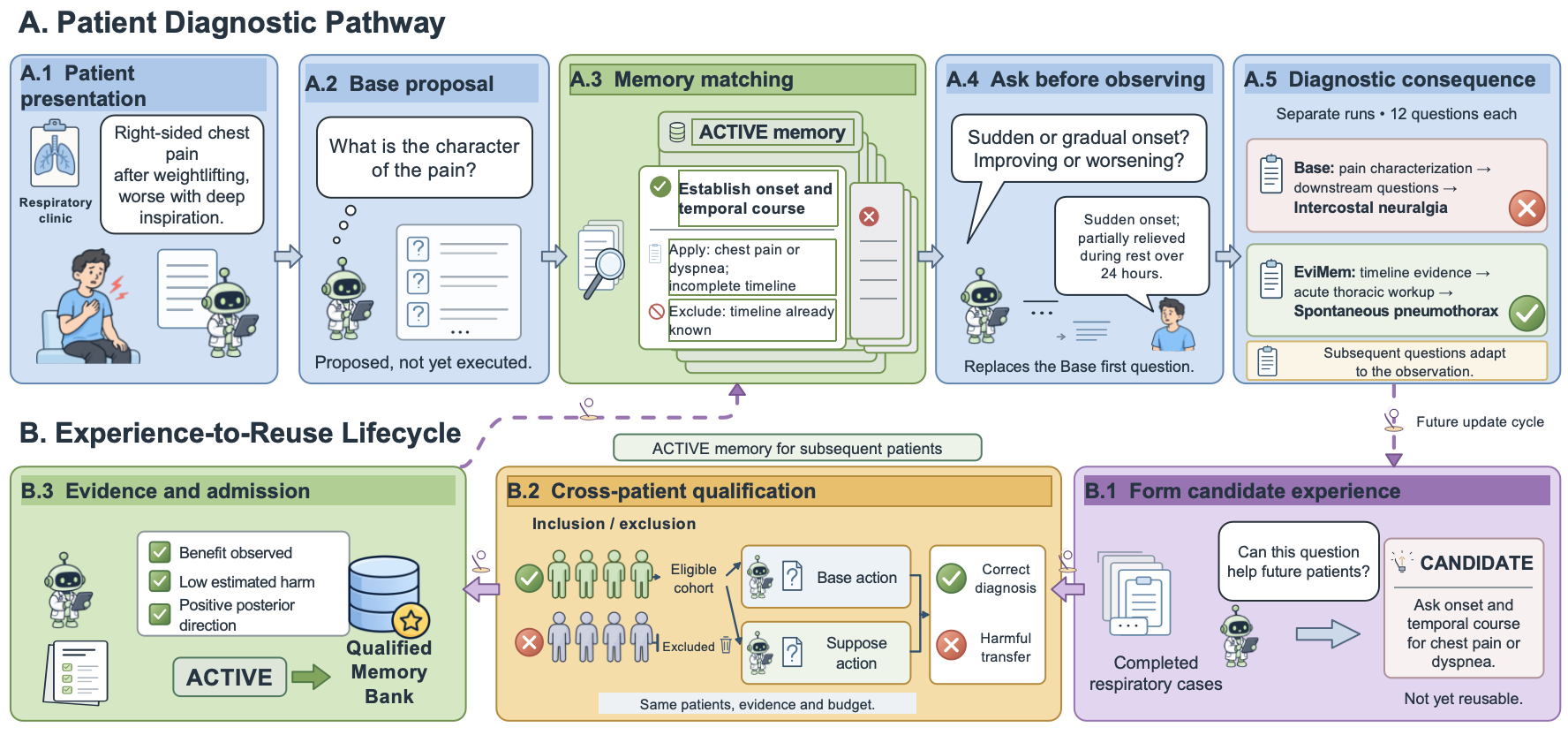}
\caption{Overview of \method{} as a closed diagnostic--memory cycle.
(A) The patient diagnostic pathway shows how qualified memory guides the
current patient. The Base agent first proposes an unexecuted initial question;
before the patient responds, an applicable \textsc{Active} memory from the
qualified memory bank may replace this proposal. The agent then uses the
resulting current-patient information to complete the subsequent consultation
and produce the final diagnosis. (B) The experience-to-reuse lifecycle shows
how an experience earns authority to guide subsequent patients. Completed
consultations are reflected on to form candidate experiences, which are
evaluated through paired Base and candidate-recommended consultations on
patient-disjoint eligible cases. The observed transfer outcomes determine each
candidate memory's reuse status; only \textsc{Active} memories enter the
qualified memory bank and participate in memory matching for subsequent
patients. Newly completed consultations can enter the next memory-update
cycle.}
\label{fig:overview}
\end{figure*}

Figure~\ref{fig:overview} links two connected cycles in \method{}: the patient
diagnostic pathway and the experience-to-reuse lifecycle. For a new patient,
the agent observes the initial information and the Base policy proposes an
unexecuted question. The system then searches the qualified memory bank for an
applicable \textsc{Active} memory, subject to its applicability and exclusion
conditions. If one is available, its recommended question replaces the Base
proposal before the response is observed. After receiving the new observation,
the agent completes the remaining consultation and produces a final diagnosis.

The completed encounter is then reflected on to produce case-derived
experiences, which are organized into candidate memories with applicability,
exclusion, and provenance information. Each candidate is evaluated on a
patient-disjoint eligible cohort by comparing the Base action with the
candidate-recommended action from the same initial patient information and
then comparing the resulting diagnostic outcomes. These cross-patient results
summarize the candidate's expected benefit, potential risk, and uncertainty
and determine its reuse status. Candidates with sufficient support become
\textsc{Active} and enter the qualified memory bank, which informs memory
matching for subsequent patients; newly completed encounters can in turn
produce further candidates, closing the cycle.

\subsection{General Formulation}

We distinguish patient cases indexed by $i$ from memory candidates indexed by
$k$. Patient $x_i=(O_{i,1},\mathcal A_i,y_i)$ contains initial observations,
available diagnostic questions, and a reference diagnosis hidden from the
agent. Let $\mathcal C$ denote the candidate-memory set and let
$\mathcal M\subseteq\mathcal C$ denote a deployable memory bank. The initial
action is selected as
\begin{equation}
    a_{i,1}=\pi(O_{i,1};\mathcal M)\in\mathcal A_i,
\end{equation}
after which the shared policy completes the remaining consultation. Given the
resulting sequence of questions and current-patient responses, the final
diagnosis is
\begin{equation}
    \hat y_i=
    f\!\left(O_{i,1},\{a_{i,t},o_i(a_{i,t})\}_{t=1}^{T}\right),
    \qquad T\leq12.
\end{equation}
Our objective is to use accumulated experience to guide the initial action and
improve the accuracy of $\hat y_i$.

\subsection{Candidate Experience Formation}

After completing patient case $x_i$, the agent retains its initial
observations, diagnostic dialogue, and outcome as a completed trajectory
$\tau_i$. A formation operator $G$ reflects on one or more related trajectories
and constructs a candidate memory
\begin{equation}
    m_k
    =G\!\left(\{\tau_i:i\in\mathcal{P}^{\mathrm{src}}_k\}\right)
    =\left(\tilde{a}_k,\phi_k,B_k\right),
\end{equation}
where $\tilde{a}_k$ is a transferable diagnostic question for reuse in
subsequent eligible patient encounters, $\phi_k$ specifies its applicability
conditions, and $B_k$ specifies its exclusion conditions, with $B_k(O)=1$
when an exclusion is present for observations $O$. The source patient set
$\mathcal{P}^{\mathrm{src}}_k$ is retained separately as the provenance of
$m_k$. The resulting candidates form $\mathcal{C}=\{m_k\}_{k=1}^{K}$.

\subsection{Cross-Patient Reuse Qualification}

A candidate is evaluated on additional patients from the patient-disjoint
Reuse Qualification cohort before it is qualified for reuse. Its applicability
and exclusion conditions first define the eligible pool
\begin{equation}
    \mathcal{Q}^{\mathrm{elig}}_k=
    \left\{x_i\in\mathcal{D}_{\mathrm{qual}}:
    \substack{\phi_k(O_{i,1})=1,\ B_k(O_{i,1})=0,\\
    \tilde a_k\in\mathcal A_i,\ i\notin\mathcal{P}^{\mathrm{src}}_k}\right\}.
\end{equation}
The frozen enrollment rule selects
$\mathcal{Q}_k=\operatorname{Enroll}_k(\mathcal{Q}^{\mathrm{elig}}_k)$.
Each Reuse Qualification patient $x_i\in\mathcal{Q}_k$ is evaluated from the
same initial observations under paired consultations: the Base arm begins with
$a_{b,i,1}=\pi(O_{i,1};\varnothing)$, whereas the memory arm begins with
$\tilde a_k$. Both arms retain the same total question budget, and subsequent
questions follow the shared policy conditioned on each arm's accumulated
dialogue history. Their final diagnoses are denoted by $\hat y_{b,i}$ and
$\hat y_{k,i}$, respectively.
Let $c_{b,i}=\mathbb{I}[\hat{y}_{b,i}=y_i]$ and
$c_{k,i}=\mathbb{I}[\hat{y}_{k,i}=y_i]$. Helpful and harmful transfer are
\begin{align}
    H_k^+ &= \sum_{x_i\in\mathcal{Q}_k}
    \mathbb{I}[c_{b,i}=0\land c_{k,i}=1],\\
    H_k^- &= \sum_{x_i\in\mathcal{Q}_k}
    \mathbb{I}[c_{b,i}=1\land c_{k,i}=0].
\end{align}
Let $n_k=|\mathcal Q_k|$. The paired net effect is
\begin{equation}
    \widehat{\Delta}_k=
    \begin{cases}
    (H_k^+-H_k^-)/n_k, & n_k>0,\\
    0, & n_k=0.
    \end{cases}
\end{equation}
The zero value is used only for bookkeeping; a candidate with $n_k=0$ cannot
be admitted. A partially pooled model summarizes the transfer outcomes of
candidate $m_k$ using the expected risk-weighted utility $\bar Z_k$ and the
posterior probabilities $q_k^+$ and $q_k^-$ that this utility is positive or
negative. The hyperparameter $\lambda$ controls the penalty assigned to
harmful transfer. Together, these quantities define the uncertainty summary
$\mathcal U_k$. The frozen value of $\lambda$ and the pooling hyperparameters
are reported in Table~\ref{tab:parameters}. The resulting Reuse Evidence Profile is
\begin{equation}
    \mathcal{E}^{\mathrm{reuse}}_k=
    \left(n_k,H_k^+,H_k^-,\widehat{\Delta}_k,\mathcal{U}_k\right).
\end{equation}
This profile summarizes empirical support for reusing $m_k$ rather than
evidence for a diagnosis.

\subsection{Memory Admission and Reuse}

The admission rule maps each Reuse Evidence Profile to
$\nu_k=g_{\mathrm{adm}}(\mathcal E_k^{\mathrm{reuse}})$, where
\begin{equation}
g_{\mathrm{adm}}(\mathcal E_k^{\mathrm{reuse}})=
\begin{cases}
\mathsf{Withheld}, & q_k^-\ge\eta_-,\\
\mathsf{Active}, & \substack{n_k\ge n_{\min},\ q_k^+\ge\eta_+,\\
\bar Z_k>0},\\
\mathsf{Insufficient}, & \text{otherwise}.
\end{cases}
\end{equation}
Here $n_{\min}$ is the minimum candidate-level support and $\eta_+$ and
$\eta_-$ are the activation and withholding thresholds. Their frozen values
are reported in Table~\ref{tab:parameters}.
A candidate is \textsc{Active} when its Reuse Qualification outcomes provide
sufficient support for reuse, \textsc{Insufficient} when the available
observations do not resolve its effect, and \textsc{Withheld} when outcomes
provide substantial support against reuse. Only
\textsc{Active} candidates enter the deployable bank
\begin{equation}
    \mathcal{M}_{\mathrm{act}}
    =\{m_k\in\mathcal{C}:\nu_k=\mathsf{Active}\}.
\end{equation}
For a new patient, the Base policy first proposes
$a_{b,i,1}=\pi(O_{i,1};\varnothing)$. The selector considers only memories in
$\mathcal M_{\mathrm{act}}$ that satisfy the applicability and exclusion
conditions and recommend an available question. Applicable memories are ranked
by the combined score $r_{ik}\bar Z_k$, which favors memories that are both
more applicable to the current patient and better supported by cross-patient
reuse outcomes. The highest-ranked memory replaces the Base proposal when its
applicability and combined scores exceed the frozen thresholds $\rho_{\min}$
and $s_{\min}$;
otherwise, the Base proposal is retained. Threshold values are reported in
Table~\ref{tab:parameters}.

\section{Experimental Setup}

\subsection{Environments and Protocol}

MedDialogRubrics is a dataset of multi-round clinical consultations. Each case
contains a patient record hidden from the agent and question-level clinical
rubrics for evaluating the consultation \cite{gong2026meddialogrubrics}. We use
a shared 12-question budget for all methods. The experimental cases are divided
into three patient-disjoint cohorts: 1,000 Source cases for candidate memory
formation, 1,000 Reuse Qualification cases for paired cross-patient evaluation
and reuse-status assignment, and 500 Fresh-Test cases used only for final
performance evaluation. Source cases enter memory formation in an accumulating
sequence. After each consultation, the diagnostic trajectory and outcome
produce case-derived experience, which is consolidated into candidate memories
as experience accumulates. Each candidate is then evaluated against the Base
action on eligible patients from the Reuse Qualification cohort to construct
its Reuse Evidence Profile and assign an \textsc{Active}, \textsc{Insufficient},
or \textsc{Withheld} status. Memory content, reuse statuses, and matching rules
are frozen before the agent completes each Fresh-Test diagnosis under the
resulting fixed policy. Table~\ref{tab:implementation} reports the
implementation of each stage.

\subsection{Comparisons and Metrics}

To examine how successive memory reuse controls affect diagnostic performance,
we compare No Memory, Raw Experience, Applicability Matching, and \method{}
under the same language model, consultation budget, and evaluation protocol.
No Memory uses no prior experience. Raw Experience directly reuses candidate
memories without patient applicability or cross-patient outcome evaluation.
Applicability Matching selects memories using their predefined applicability
conditions, while \method{} further requires cross-patient reuse
qualification. This staged comparison isolates the contributions of experience
reuse, patient applicability, and cross-patient qualification. Additional
controls for candidate formation, memory consolidation, and admission are
reported in Table~\ref{tab:mdr-controls}.

Final-diagnosis Accuracy after the complete consultation is the primary
endpoint. To further characterize the effect of memory reuse, we report the
Accuracy change relative to No Memory, intervention coverage, and helpful and
harmful prediction transfer. Primary results are averaged over three frozen
executions, and statistical uncertainty is estimated using paired patient-level
bootstrap 95\% confidence intervals.

All methods are evaluated using matched language model and decoding
configurations. Model specifications, prompts, evaluator settings, and
implementation details are reported in Appendix~\ref{app:implementation}.

\section{Results}

\subsection{Primary deployable evaluation}

Table~\ref{tab:main-results} reports the Fresh-Test results. No Memory obtains
$55.13\pm0.81\%$ Accuracy. Raw Experience reaches $56.07\pm0.76\%$, a
$0.93$-point increase with a 95\% CI of $[-1.93,3.73]$. Applicability Matching
reaches $58.00\pm0.35\%$, a $2.87$-point increase with a 95\% CI of
$[-0.13,5.87]$. \method{} reaches $61.87\pm0.92\%$, improving over No Memory
by $6.73$ points (95\% CI $[3.80,9.73]$), over Raw Experience by $5.80$ points
(95\% CI $[2.33,9.27]$), and over Applicability Matching by $3.87$ points
(95\% CI $[0.87,7.00]$).

\begin{table*}[t]
\caption{Final diagnostic results on the held-out Fresh-Test cohort after the
memory bank is frozen. All methods use the same test cases, agent backbone, and
12-question budget. Results are mean $\pm$ sample SD over three runs under
fixed memory-bank and evaluation settings; 95\% CIs for Accuracy differences
are paired patient-level bootstrap intervals relative to No Memory.
H$^+$/H$^-$ denote the mean numbers of helpful and harmful prediction transfers
per run, and Intervene denotes the percentage of cases in which memory changes
the Base agent's initial action selection.}
\label{tab:main-results}
\centering
\footnotesize
\begin{tabular}{lrrrr}
\toprule
Method & Accuracy & $\Delta$ [95\% CI] & H$^+$/H$^-$ & Intervene (\%) \\
\midrule
No Memory & $55.13\pm0.81$ & Reference & 0 / 0 & 0.0 \\
Raw Experience & $56.07\pm0.76$ & $+0.93$ $[-1.93,3.73]$ & 47.0 / 42.3 & 100.0 \\
Applicability Matching & $58.00\pm0.35$ & $+2.87$ $[-0.13,5.87]$ & 52.7 / 38.3 & 85.4 \\
\textbf{\method{}} & $\mathbf{61.87\pm0.92}$ & $\mathbf{+6.73}$ $\mathbf{[3.80,9.73]}$ & \textbf{60.3 / 26.7} & \textbf{70.8} \\
\bottomrule
\end{tabular}
\end{table*}

Raw Experience produces 47.0 helpful and 42.3 harmful transfers per run at
100.0\% intervention coverage, corresponding to a net transfer of 4.7.
Applicability Matching produces 52.7 helpful and 38.3 harmful transfers at
85.4\% coverage, corresponding to a net transfer of 14.4. \method{} intervenes
in 354 of 500 Fresh-Test cases (70.8\%) and produces 60.3 helpful and 26.7
harmful transfers per run, corresponding to a net transfer of 33.6. Additional
control results are reported in Table~\ref{tab:mdr-controls}.

\subsection{Memory qualification and reuse status}

\begin{figure*}[t]
  \centering
  \includegraphics[width=\textwidth]{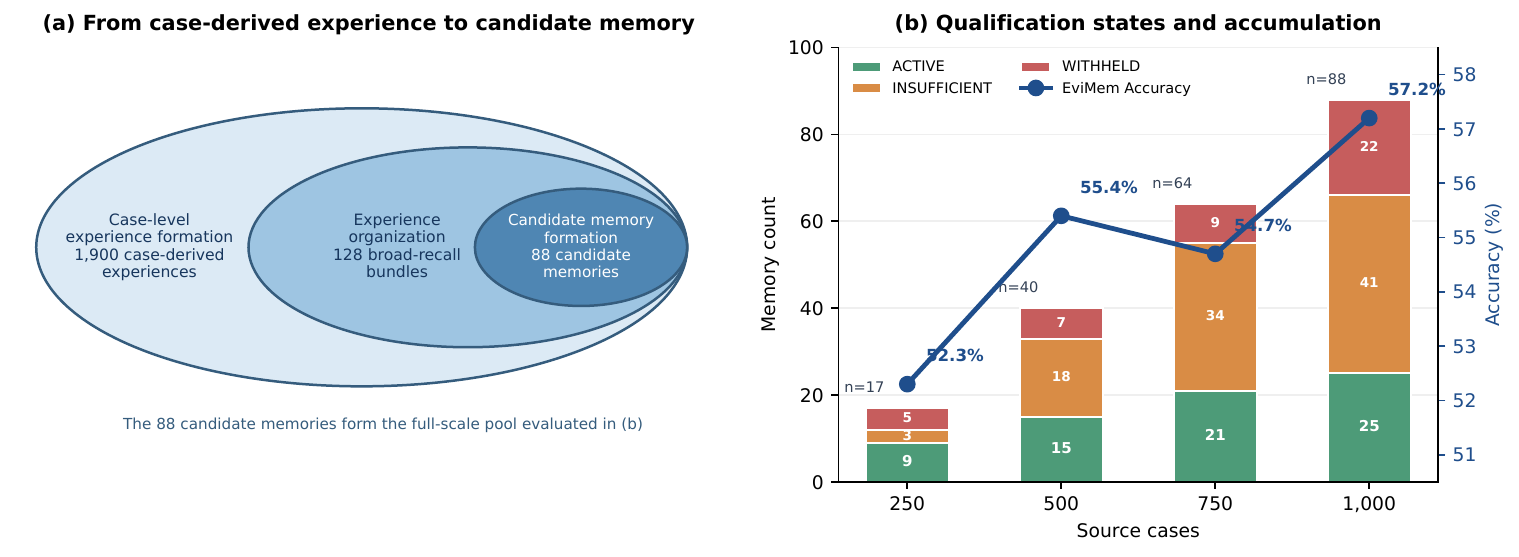}
  \caption{Experience formation, qualification, and accumulation in
  \method{}. (a) At the full 1,000-Source-case checkpoint, 1,900 case-derived
  experiences are organized into 128 broad-recall bundles and consolidated
  into 88 candidate memories. (b) For memory banks independently rebuilt from
  250, 500, 750, and 1,000 Source cases, stacked bars show the numbers and
  composition of \textsc{Active}, \textsc{Insufficient}, and
  \textsc{Withheld} memories. The 88 candidates at 1,000 Source cases
  correspond to the full-scale candidate pool in (a). The line on the right
  axis reports \method{} Accuracy under patient-disjoint two-direction
  cross-fit evaluation; this accumulation analysis is separate from the
  primary Fresh-Test evaluation.}
  \label{fig:experience-summary}
\end{figure*}

Figure~\ref{fig:experience-summary}(a) summarizes the progression from
case-derived experience to reuse-status assignment. From 1,000 Source cases,
MedDialogRubrics produces 1,900 case-derived experiences, which are organized
into 128 broad-recall bundles and consolidated into 88 candidate memories.
Cross-patient qualification assigns 25 candidates \textsc{Active}, 41
\textsc{Insufficient}, and 22 \textsc{Withheld} status, corresponding to
28.4\%, 46.6\%, and 25.0\% of the candidate pool, respectively.

Figure~\ref{fig:experience-summary}(b) reports independently rebuilt memory
banks at four accumulation scales. At 250, 500, 750, and 1,000 Source cases,
the banks contain 17, 40, 64, and 88 candidate memories. The corresponding
\textsc{Active} counts are 9, 15, 21, and 25; the
\textsc{Insufficient} counts are 3, 18, 34, and 41; and the
\textsc{Withheld} counts are 5, 7, 9, and 22. Across the four checkpoints,
the candidate pool increases by 71 memories and the \textsc{Active} bank
increases by 16 memories. Two-direction patient-disjoint cross-fit Accuracy is
52.3\%, 55.4\%, 54.7\%, and 57.2\%, yielding an overall increase of 4.9 points
from 250 to 1,000 Source cases.

The accumulation analysis uses independently rebuilt banks and two-direction
cross-fit evaluation. In the separate primary Fresh-Test evaluation, the
frozen full-scale \textsc{Active}-only policy obtains 61.87\% Accuracy at
70.8\% intervention coverage. Complete control results are reported in
Table~\ref{tab:mdr-controls}.

\subsection{Transfer outcomes}

\begin{figure*}[t]
  \centering
  \includegraphics[width=.8\textwidth]{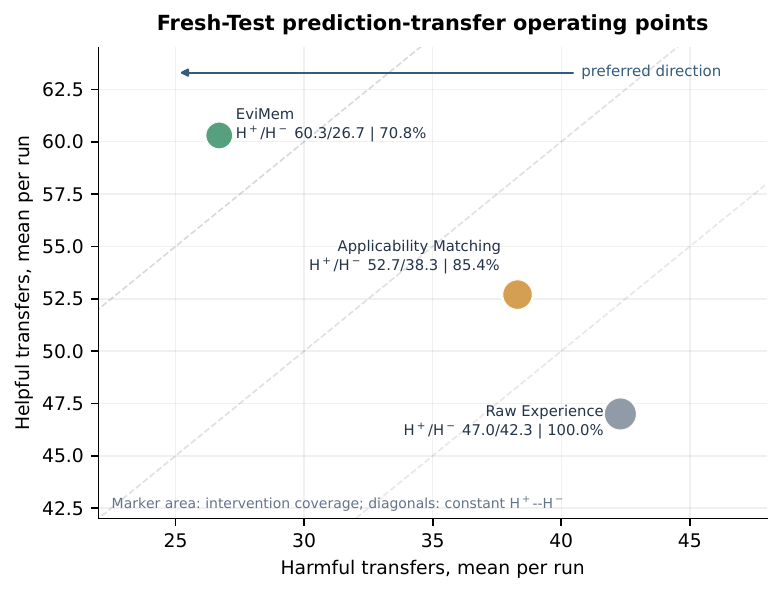}
  \caption{Fresh-Test prediction-transfer operating points across memory reuse
  policies. The horizontal axis reports mean harmful prediction transfers per
  run, and the vertical axis reports mean helpful prediction transfers, so the
  upper-left direction corresponds to more helpful and fewer harmful changes.
  Marker area and percentage labels denote intervention coverage; dashed
  diagonals indicate constant net transfer $H^+-H^-$.}
  \label{fig:safety-utility}
\end{figure*}

Figure~\ref{fig:safety-utility} reports the Fresh-Test transfer operating
points. Raw Experience produces 47.0 helpful and 42.3 harmful transfers at
100.0\% intervention coverage; Applicability Matching produces 52.7 and 38.3
at 85.4\% coverage; and \method{} produces 60.3 and 26.7 at 70.8\% coverage.
Across the three policies, the operating point moves toward the preferred
upper-left region of the figure, with more helpful transfers, fewer harmful
transfers, and a smaller intervention marker.

\method{} occupies the closest position to this region while intervening in
the smallest proportion of cases. Its lower coverage indicates that
cross-patient qualification prevents a larger fraction of candidate memories
from replacing the Base proposal. Despite intervening less frequently,
\method{} produces the highest helpful-transfer count and the lowest
harmful-transfer count, concentrating reuse on candidate memories with more
favorable observed transfer outcomes.

\section{Discussion}

In this study, we examined how clinical agent memory can move from case-level
experience accumulation toward evidence-governed reuse. We introduced
\method{}, which treats case-derived experience from completed encounters as
candidate memory hypotheses, constructs Reuse Evidence Profiles through paired
evaluation on additional eligible patients, and uses these profiles to assign
reuse statuses. On MedDialogRubrics, qualified \textsc{Active} memories improve
final-diagnosis Accuracy over both No Memory and applicability-based reuse,
while producing more helpful transfers, fewer harmful transfers, and lower
intervention coverage. As the number of completed Source cases increases, the
candidate and \textsc{Active} memory banks expand and overall diagnostic
performance improves. The improvement remains positive under deterministic
exact-match and containment scoring, although the absolute Accuracy depends on
the evaluation rule; complete sensitivity results are reported in
Table~\ref{tab:evaluator-sensitivity}.

From Raw Experience, which directly reuses the candidate pool, to
Applicability Matching and then cross-patient qualification with \method{},
Accuracy increases from 56.07\% to 58.00\% and 61.87\%, while intervention
coverage decreases from 100.0\% to 85.4\% and 70.8\%. Helpful transfers
increase from 47.0 to 52.7 and 60.3 per run, whereas harmful transfers decrease
from 42.3 to 38.3 and 26.7. Importantly, the reduction in coverage is not
accompanied by fewer beneficial changes: compared with Raw Experience,
\method{} intervenes in fewer cases while producing 13.3 more helpful transfers
and 15.6 fewer harmful transfers per run. This progression shows that broader
experience use does not necessarily yield more effective reuse. Applicability
Matching addresses whether a candidate is relevant to the current presentation,
but relevance alone does not establish that following the candidate improves
the subsequent diagnostic trajectory. Cross-patient qualification adds this
outcome-based distinction, withholding reuse authority from candidates that are
applicable but insufficiently supported or associated with outcomes against
reuse. The resulting operating point therefore reflects more selective
intervention.

The accumulation process provides a complementary view. As Source cases
increase from 250 to 1,000, candidate memories increase from 17 to 88,
\textsc{Active} memories increase from 9 to 25, and cross-fit Accuracy increases
from 52.3\% to 57.2\%. At the final checkpoint, 1,900 case-derived experiences
are organized into 128 broad-recall bundles and consolidated into 88 candidate
memories. Cross-patient qualification assigns 25 candidates \textsc{Active},
41 \textsc{Insufficient}, and 22 \textsc{Withheld} status. Thus, only 28.4\%
of the candidate memories enter the reusable memory bank at this checkpoint.
These stages serve distinct roles in memory evolution: broad-recall grouping
organizes related experiences, semantic consolidation converts overlapping
lessons into candidate memories with defined scopes, and cross-patient
qualification evaluates whether those candidates have obtained sufficient
support for reuse. The progression from 1,900 experiences to 88 candidates and
ultimately 25 \textsc{Active} memories shows how accumulated trajectories are
progressively transformed into a smaller set of empirically qualified memories
that can influence subsequent diagnostic decisions.

As experience accumulates, the number of \textsc{Insufficient} memories
increases from 3 at 250 Source cases to 41 at 1,000, while the number of
\textsc{Active} memories increases from 9 to 25. This suggests that candidate
formation can outpace the accumulation of decisive cross-patient support:
more memories exhibit unresolved, and in some cases directionally promising,
transfer effects but have not yet earned reuse authority. With additional
eligible patients, these memories may accumulate sufficient support for reuse
or reveal outcomes against it. The growing \textsc{Insufficient} pool
therefore highlights the central distinction of \method{}: experience
accumulation expands the set of candidate memories, whereas cross-patient
evidence determines which candidates have earned reuse authority.

\section{Limitations}

First, we evaluate \method{} on a single benchmark with one agent backbone and
without external-site validation. The observed gains may therefore depend on
the patient distribution, consultation format, and model used in
MedDialogRubrics. Evaluation across additional institutions, populations,
clinical specialties, and agent backbones is needed to establish
generalizability.

Second, the controlled consultation environment does not reproduce the full
clinical diagnostic pipeline. \method{} guides diagnostic inquiry within a
simulated multi-round dialogue, but does not model the complete integration of
physical examination, laboratory and imaging studies, clinician oversight,
workflow constraints, treatment decisions, and follow-up. Improved diagnostic
performance in this setting therefore does not by itself establish readiness
for clinical implementation.

Finally, the Reuse Evidence Profiles provide retrospective empirical support
for memory reuse within frozen benchmark cohorts; they are not equivalent to
clinical evidence or causal effects on patient outcomes. Harmful transfer
remains possible, and the estimated effects depend on the evaluation protocol
and operational admission rules. Future work should move toward preregistered,
prospective, multi-site evaluation with independent clinical adjudication,
broader patient populations, and clinically meaningful outcomes. It should
also examine how reuse authority is updated under population and practice
drift as additional eligible patients are observed.

\section{Ethical Considerations}

MedDialogRubrics contains synthetically constructed patient cases and is used
only as a controlled research benchmark. This study involved no patient
recruitment, patient contact, clinical intervention, or access to identifiable
private health information.

\section{Data Availability}

MedDialogRubrics is available through its original public release
\cite{gong2026meddialogrubrics}.

\section{Code Availability}

To preserve anonymity during double-blind review, we omit the identifying
repository link. Code and configurations supporting candidate experience
formation, cross-patient reuse qualification, memory selection, multi-round
diagnostic inference, and evaluation will be made publicly available upon
publication.

\section{Conclusion}

We introduced \method{}, a framework that separates case-level experience
formation from cross-patient reuse qualification and status-aware selection,
taking a step toward clinical diagnostic agents whose accumulated experience
receives reuse authority through empirically measured benefit, harm,
uncertainty, and applicability to the current patient.

\clearpage
\raggedbottom
\appendices
\twocolumn[{\begin{minipage}{\textwidth}
\section{Implementation Details}
\label{app:implementation}

Table~\ref{tab:implementation} maps the shared lifecycle to its
MedDialogRubrics implementation. The primary test policy is pre-answer,
\textsc{Active}-only, and budget matched.

\begingroup
\expandafter\def\csname @captype\endcsname{table}
\caption{Implementation of \method{} on MedDialogRubrics. LLM components use
the same frozen agent backbone, and deterministic components are identified in
the table. During Fresh-Test action selection, the agent and memory selector
cannot access the current patient's reference diagnosis, later answers, or
test outcomes.}
\label{tab:implementation}
\centering
\footnotesize
\begin{tabularx}{\textwidth}{p{2.5cm}p{1.7cm}X}
\toprule
Component & Type & Implementation \\
\midrule
Candidate formation & LLM + rules & Source consultations are broadly
clustered and semantically consolidated into an inquiry,
applicability/exclusion conditions, counterexamples, harms, and retained source
provenance. \\
Eligibility & Rules / LLM & A frozen assessor sees only department, chief
complaint, and candidate boundaries; it cannot see the hidden record,
reference diagnosis, later answers, or outcomes. \\
Patient response & LLM & A controlled patient model sees the
diagnosis-sanitized hidden record and answers only the question asked; the
doctor never sees that record. \\
Paired evaluation & LLM + rules & Base and memory consultations share the
same case and 12-question budget; a selected memory question replaces the
first Base question. Later questions are generated from each arm's resulting
dialogue history. \\
Transfer estimation & Deterministic & Partially pooled helpful/harmful estimates
combine global, inquiry-family, department-family, and candidate levels. \\
Admission & Deterministic & A risk-weighted posterior rule assigns
\textsc{Active}, \textsc{Insufficient}, or \textsc{Withheld}. \\
Fresh-Test selection & LLM + rules & Frozen applicability score multiplied by
reuse evidence among \textsc{Active} candidates; otherwise the Base first
question is retained. \\
Diagnosis evaluation & Deterministic / LLM & Frozen semantic-equivalence
judge; normalized exact match and containment are deterministic sensitivities. \\
\bottomrule
\end{tabularx}
\endgroup
\vspace{1em}
\end{minipage}}]

\begin{table}[H]
\caption{Experimental settings and hyperparameters frozen before Fresh-Test
evaluation. Thresholds are operational screening rules for memory admission
and selection.}
\label{tab:parameters}
\centering
\footnotesize
\begin{tabularx}{\columnwidth}{>{\raggedright\arraybackslash}p{2.4cm}>{\raggedright\arraybackslash}X}
\toprule
Setting & Value \\
\midrule
Task / test size & Chinese multi-round consultation; 500 Fresh-Test cases from
a 4,700-case release \\
Agent / executions & Gemma-4-26B-A4B-it; three frozen runs \\
Acquisition budget & Twelve questions; the memory question replaces the first
Base question \\
Reuse Qualification data & 1,000 cases, disjoint from Source and Fresh Test \\
Pooling hierarchy & Global $\rightarrow$ inquiry family $\rightarrow$
department family $\rightarrow$ candidate \\
Pooling strengths $(\kappa_f,\kappa_d,\kappa_k)$ & $(8,6,4)$ \\
Global Dirichlet prior $\boldsymbol\alpha_0$ & $(0.5,0.5,2.0)$ for
helpful/harmful/neutral \\
Posterior draws $L$ & 50,000 \\
Harm penalty $\lambda$ & 1.5 \\
Activation threshold $\eta_+$ & .75 \\
Withholding threshold $\eta_-$ & .80 \\
Minimum candidate support $n_{\min}$ & 2 \\
Minimum applicability $\rho_{\min}$ & .50 \\
Minimum matching score $s_{\min}$ & .005 \\
Primary reuse & Pre-answer \textsc{Active}-only; 70.8\% intervention \\
\bottomrule
\end{tabularx}
\end{table}

\newpage
\section{Detailed Controls}
\label{app:controls}

Applicability Matching selects candidate memories using their predefined
applicability conditions without cross-patient reuse qualification.

\begin{table}[H]
\caption{Additional controls on the MedDialogRubrics Fresh-Test cohort.
Accuracy is mean $\pm$ sample SD over three runs; Gain CI is the paired
patient-level bootstrap 95\% interval for the Accuracy difference relative to
No Memory. H$^+$/H$^-$ denote the mean numbers of helpful and harmful
prediction transfers per run.}
\label{tab:mdr-controls}
\centering
\footnotesize
\resizebox{\columnwidth}{!}{%
\begin{tabular}{lrrr}
\toprule
Method & Accuracy & Gain CI & H$^+$/H$^-$ \\
\midrule
No Memory & $55.13\pm0.81$ & Reference & 0/0 \\
Raw Experience & $56.07\pm0.76$ & $[-1.93,3.73]$ & 47.0/42.3 \\
Dense Curated & $57.20\pm1.40$ & $[-0.80,4.93]$ & 51.3/41.0 \\
Random Curated & $58.67\pm0.64$ & $[0.60,6.47]$ & 55.0/37.3 \\
Applicability Matching & $58.00\pm0.35$ & $[-0.13,5.87]$ & 52.7/38.3 \\
\method{} (ACTIVE-only) & $61.87\pm0.92$ & $[3.80,9.73]$ & 60.3/26.7 \\
\bottomrule
\end{tabular}}
\end{table}

The ACTIVE-only rerank intervenes in 354/500 cases and yields 60.3/26.7 mean
helpful/harmful transfers.

\subsection{Diagnosis-evaluator sensitivity}

\begin{table}[H]
\caption{Sensitivity of the primary \textsc{Active}-only policy to the final
diagnosis evaluation rule. No Memory and \method{} report Accuracy under each
rule; Gain and its paired patient-level bootstrap 95\% CI are relative to No
Memory.}
\label{tab:evaluator-sensitivity}
\centering
\footnotesize
\resizebox{\columnwidth}{!}{%
\begin{tabular}{lrrr}
\toprule
Scoring rule & No Memory & \method{} & Gain [95\% CI] \\
\midrule
Primary Gemma judge & 55.13 & 61.87 & $+6.73$ $[3.80,9.73]$ \\
Normalized exact match & 8.73 & 11.73 & $+3.00$ $[1.13,5.00]$ \\
Normalized containment & 18.53 & 22.40 & $+3.87$ $[1.53,6.33]$ \\
\bottomrule
\end{tabular}}
\end{table}

\subsection{Illustrative inference case}

Table~\ref{tab:mdr-case-memory} presents the qualified memory used in one
post hoc helpful-transfer example, and Table~\ref{tab:mdr-case-inference}
compares the resulting trajectories. This example illustrates information
flow; it was not used for qualification, model selection, or additional
efficacy estimation.

\begin{table}[H]
\caption{\textsc{Active} memory card used in the illustrative case. The table
reports its hypothesis, applicability and exclusion conditions, recommended
action, comparator, endpoint, Reuse Evidence Profile structure, and frozen
reuse status.}
\label{tab:mdr-case-memory}
\centering
\footnotesize
\begin{tabularx}{\columnwidth}{p{1.55cm}X}
\toprule
Field & Qualified experience \\
\midrule
Memory ID & \texttt{mdr\_cluster\_44523d3d720e} \\
Hypothesis & The onset pattern and subsequent course can distinguish acute
thoracic events from musculoskeletal or neuropathic pain. \\
Eligibility & Respiratory presentation with acute unilateral chest pain or
dyspnea for which onset and temporal evolution are unresolved. \\
Exclusions & Established cause, hemodynamic instability requiring immediate
management, or onset/course already available. \\
Action & ``Did the symptom begin suddenly or gradually, and has it worsened,
improved, or remained stable since onset?'' \\
Comparator & The Base agent's first question from the same initial evidence. \\
Endpoint & Correct final diagnosis after the complete 12-question consultation. \\
Reuse profile & $\mathcal E_k^{\mathrm{reuse}}=(n_k,H_k^+,H_k^-,
\widehat{\Delta}_k,\mathcal U_k)$, summarizing eligible paired comparisons,
observed transfer outcomes, net effect, and uncertainty. \\
Status & \textsc{Active}. \\
\bottomrule
\end{tabularx}
\end{table}

\newpage
\begin{table}[H]
\caption{Base and \method{} consultation trajectories for case
\texttt{mdr\_02243}. Both agents receive the same initially visible patient
information. \method{} replaces the Base first question with one recommended
by a matched \textsc{Active} memory, producing a different first
current-patient observation. Later questions follow each arm's resulting
dialogue history, and both diagnoses are produced under the same 12-question
budget.}
\label{tab:mdr-case-inference}
\centering
\footnotesize
\begin{tabularx}{\columnwidth}{p{1.3cm}X X}
\toprule
Stage & Base & \method{} \\
\midrule
Visible initial input & \multicolumn{2}{p{\dimexpr\columnwidth-1.3cm-6\tabcolsep\relax}}{Respiratory clinic; chest pain after weight
lifting, worse with deep inspiration.} \\
Reference (reader only) & \multicolumn{2}{p{\dimexpr\columnwidth-1.3cm-6\tabcolsep\relax}}{Spontaneous pneumothorax.} \\
First action & Base-selected question & Asks whether onset was sudden or
gradual and how symptoms evolved \\
First response & Response to the Base question & Sudden onset; gradually
improving at rest over the previous 24 hours \\
Later dialogue & Generated from the Base history & Generated from the history
containing the memory-selected first response \\
Budget & 12 questions & 12 questions \\
Final diagnosis & Intercostal neuralgia (incorrect) & Spontaneous pneumothorax
(correct) \\
\bottomrule
\end{tabularx}
\end{table}

\clearpage
\IEEEtriggercmd{\newpage}
\IEEEtriggeratref{16}
\bibliographystyle{IEEEtran}
\bibliography{references}
\end{document}